\documentclass[journal]{IEEEtran}

\usepackage{amsmath,amssymb,amsfonts}
\usepackage{graphicx}
\usepackage{textcomp}
\usepackage{listings}
\usepackage{xcolor}
\usepackage{booktabs}
\usepackage{cite}
\usepackage{url}
\usepackage{enumitem}
\usepackage{hyperref}
\usepackage{subcaption}

\begin{document}

\title{LFO-BTG: A Symbolic Connection Approach for Decoupling Probabilistic VLM Planning and Execution via First-Principles Skills and Typed Behavior Trees}

\author{Yoshihiro Sato, Sunhwi Kang, and Katsushi Ikeuchi%
\thanks{Y. Sato is with Kyoto University of Advanced Science (KUAS), Kyoto, Japan (e-mail: sato.yoshihiro@kuas.ac.jp).}%
\thanks{S. Kang is with Panasonic, Osaka, Japan (e-mail: kang.sunhwi@jp.panasonic.com).}%
\thanks{K. Ikeuchi is with Irobomation LLC, Redmond, WA, USA (e-mail: irobomation@gmail.com).}}

\maketitle

\begin{abstract}
End-to-end Vision-Language-Action (VLA) models face high data collection costs, non-determinism, and fine-tuning requirements for real-world deployment. Approximately two years ago, we developed \textbf{Operation Builder}~\cite{Wake2025} together with the \textbf{TSS framework}~\cite{sasabuchi2023task}\cite[Ch. 2]{Ikeuchi2026LfO2}, which decoupled LLM-based task planning from execution via a human-readable symbolic intermediate representation---a behavior tree. Because LLMs at that time could not reliably compose long-horizon behavior trees directly from fine-grained skills, Operation Builder required macro-skills (\textit{task-cohesions}) whose ``where-to-do'' (operand) parameters had to be acquired beforehand from human demonstrations via Learning from Observation (LfO)~\cite{Ikeuchi2026LfO2}.

Leveraging recent advances in general-purpose Vision-Language Models (VLMs), we propose \textbf{LFO-Behavior Tree Generator (LFO-BTG)} as the next-generation evolution of this paradigm. Rather than maintaining our discontinued TSS runtime platform, we adopt the increasingly popular open execution engine of \textbf{Graph-as-Policies (GaP)} (UC Berkeley)\cite{GaP2026} solely as a deterministic runtime for typed Directed Acyclic Graphs (\texttt{workflow.json}), while replacing GaP's dedicated multi-stage inference engine with a single model-agnostic, general-purpose VLM agent. Crucially, the skills executed on this runtime are our own \textbf{first-principles LfO skill library} (\texttt{SKILL.md}), grounded in LfO 2.0 and comprising grasping skills from Yoshikawa's closure theory (3 categories) and manipulation skills from Kuhn-Tucker contact-state transitions (12 skills).

Experiments show that modern VLMs can directly compose these fine-grained, principled skills to complete tasks such as bottle transfer and pick-handover-insert without prior human demonstrations. Through video-based closed-loop self-debugging, a single VLM agent autonomously combines skill code refinement (CaP-like) and graph operand updates (GaP-like), completing a three-subgraph workflow in 2--3 turns (1--2 minutes) versus 27 API calls for GaP's native generator. Finally, a T-shirt folding study highlights where human-in-the-loop intervention remains useful for deformable objects.
The code, skill library (\texttt{SKILL.md}), and project page are available at \url{https://github.com/katsushi-ikeuchi/LFO-BTG}.

\end{abstract}


\section{Introduction}

\subsection{Background and Challenges}
Enabling robots to autonomously execute diverse long-horizon tasks is a longstanding challenge in robotics and embodied AI. Recently, end-to-end generalist robot policies (VLA models)---exemplified by OpenVLA~\cite{Kim2024OpenVLA}, $\pi_{0.7}$~\cite{PI2026pi07}, FLOWER~\cite{Reuss2025FLOWER}, and NVIDIA GR00T N1.7~\cite{NVIDIA2025GR00T}---that directly map visual and linguistic inputs to robot actions have advanced rapidly. However, when deploying these models to site-specific environments, camera configurations, and robotic hands, they often fail to achieve sufficient performance out of the box, making additional fine-tuning indispensable. During fine-tuning, the scarcity of high-quality demonstration datasets becomes a severe bottleneck; particularly for long-horizon tasks involving diverse action patterns and conditional branching, the cost of collecting data covering all variations and retraining the model is prohibitively high. Moreover, end-to-end approaches that couple perception and action generation within a single latent space suffer from practical deployment issues, including inference latency, non-determinism, and difficulty in diagnosing failures and executing safe recovery.

\subsection{Prior Approaches and Limitations}
\begin{figure}
    \centering
    \includegraphics[width=1.0\linewidth, trim={0 3.3cm 0 6.1cm}, clip]{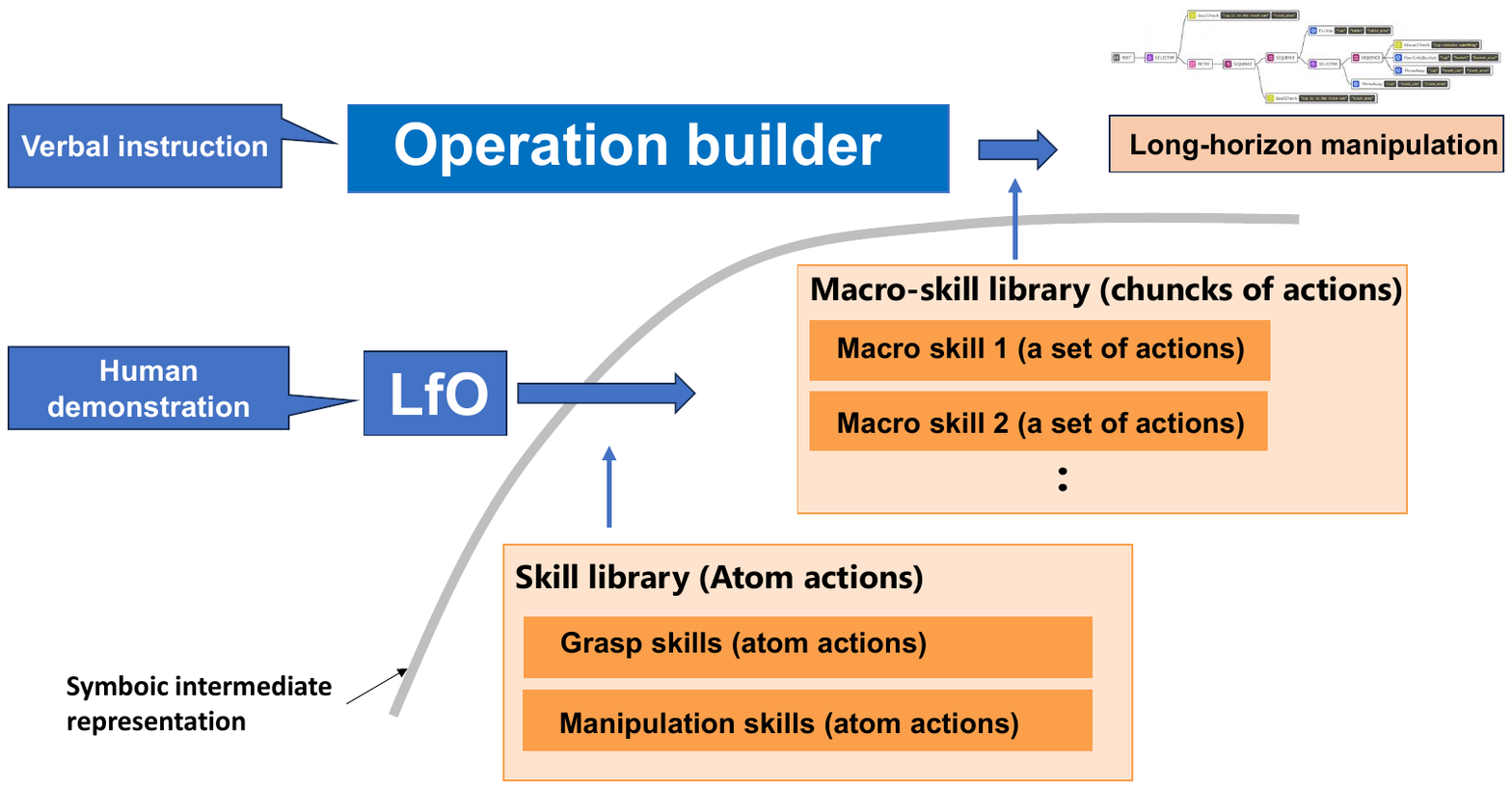}
    \caption{Operation builder~\cite{Wake2025} and LfO~\cite{Ikeuchi2026LfO2} for generating long-horizon tasks}
    \label{fig:OB}
\end{figure}

To address these issues, grounded in the philosophy of \textbf{Learning-from-Observation 2.0 (LfO 2.0)}~\cite{Ikeuchi2026LfO2}---which structures tasks by separating ``what-to-do'' (operation) from ``where-to-do'' (operand)---we previously developed \textbf{Operation Builder}~\cite{Wake2025} alongside our custom execution runtime platform, the \textbf{TSS framework}~\cite{sasabuchi2023task},\cite[Ch.2]{Ikeuchi2026LfO2}. Together, they decoupled a VLM/LLM-based task planner from low-level execution agents via a human-readable symbolic intermediate representation (a behavior tree). See Figure~\ref{fig:OB}.

Because LLMs approximately two years ago lacked the reasoning capability to reliably compose long-horizon behavior trees directly from fine-grained atomic skills, Operation Builder required macro-skills (\textit{task-cohesions}) as building blocks and assembled them to generate long-horizon tasks. These macro-skills were constructed using LfO system~\cite{Ikeuchi2026LfO2}, which extracted the ``where-to-do'' (operand) parameters---such as where and in what orientation to grasp an object, and along which path to transport and place it---from human demonstrations. Consequently, the necessity of preparing human demonstrations via LfO to build each macro-skill severely restricted system scalability.

Meanwhile, \textbf{Graph-as-Policies (GaP)}~\cite{GaP2026}, proposed by the UC Berkeley group, independently popularized a similar decoupled architecture by representing action policies as typed behavior trees (\texttt{workflow.json}). By enabling pre-execution static verification and deterministic control that eliminates LLM calls at runtime, GaP overcame the pre-verification and reusability limitations of Code-as-Policies (CaP)~\cite{Liang2023CaP}. 
Rather than maintaining our discontinued TSS runtime platform, we adopt GaP's open execution engine as a standardized deterministic runtime. Nevertheless, GaP's automated generation engine (\texttt{gap generate}) requires a multi-stage, multi-agent architecture with back-and-forth meta-tool invocations, resulting in high maintenance costs and requiring numerous API calls and significant time even for generating a small number of subgraphs. Furthermore, it lacks prior reasoning about physical dimensional constraints in certain cases, revealing a structural problem in which the design of dedicated planners struggles to keep pace with the rapid evolution of general-purpose foundation models.

\subsection{Our Approach and Contributions}
In this study, by leveraging the advanced commonsense knowledge and spatial reasoning capabilities of latest-generation general-purpose VLMs, we propose \textbf{LFO-Behavior Tree Generator (LFO-BTG)}, a new framework that evolves our Operation Builder paradigm while eliminating dependency on human demonstrations. Rather than maintaining our discontinued TSS runtime platform, we adopt the increasingly popular \textbf{Graph-as-Policies (GaP)}~\cite{GaP2026} open runtime solely as our execution engine, while removing the need for GaP's dedicated inference engine. Going beyond merely ``replacing GaP's inference engine with another VLM,'' we present the following three points as the primary academic contributions of this work:

\begin{enumerate}[label=\arabic*), leftmargin=*]
    \item \textbf{Design Methodology for Loosely Coupling Probabilistic Reasoning and Deterministic Control via a Symbolic Intermediate Representation:} Inheriting the readable decoupling strength of Operation Builder and TSS, we decouple a probabilistic general-purpose VLM responsible for perception, planning, and debugging from a deterministic skill execution platform (GaP runtime) using a typed DAG (\texttt{workflow.json}) readable by both the VLM and humans. This achieves both the flexibility for the VLM to directly interpret and edit operators (skills) and operands (spatial/geometric parameters), and high reproducibility and auditability with zero VLM calls during real-world execution.
    \item \textbf{Minimal and Sufficient LfO Skill Abstraction Based on Physical and Geometric First Principles:} Instead of enumerating a large number of action skills bottom-up, we construct a verified skill library (\texttt{SKILL.md}) executed on the GaP runtime by applying Yoshikawa's closure theory~\cite{Yoshikawa1990Foundations} (3 categories: active-force, passive-force, and passive-form/lazy closure) with Soft Actor-Critic (SAC) reinforcement learning for grasping, and contact-state transition classification via Kuhn-Tucker theory~\cite{kuhn1957linear} (extracting high-frequency canonical operations from the 20 physically possible transitions) for manipulation. This provides a structured action space that general-purpose VLMs can manipulate reliably without breaking down.
    \item \textbf{Emergence of Video-Based Closed-Loop Self-Debugging and Hybrid CaP/GaP Refinement:} We demonstrate a closed-loop mechanism in which the VLM visually inspects simulation execution videos, identifies physical failure causes, and applies corrections. Within this process, we show that the VLM autonomously combines a CaP-like approach (extending the arguments of an existing Python skill) and a GaP-like approach (updating parameters of DAG nodes), while also clarifying the boundary conditions of its effectiveness between rigid-body and deformable-object (human-in-the-loop) tasks.
\end{enumerate}

\section{Related Work}

\subsection{End-to-End Vision-Language-Action (VLA) Models}
Recently, end-to-end generalist robot policies (VLA models) built upon large-scale VLMs to directly predict robot actions have been actively studied. Models such as OpenVLA~\cite{Kim2024OpenVLA}, $\pi_0$~\cite{Black2024Pi0}, $\pi_{0.7}$~\cite{PI2026pi07}, FLOWER~\cite{Reuss2025FLOWER}, and NVIDIA GR00T N1.7~\cite{NVIDIA2025GR00T} have demonstrated flexible manipulation capabilities conditioned on language instructions by training on diverse demonstration datasets. However, these approaches are probabilistic methods that couple perception and action generation within a single black-box latent space, requiring additional fine-tuning and massive data collection to adapt to environment-specific camera configurations and robot hands. In particular, for long-horizon tasks involving conditional branching and diverse action patterns, non-determinism at runtime and the difficulty of safe recovery and root-cause analysis upon failure remain open challenges.

\subsection{Learning from Observation (LfO), Operation Builder, and the TSS Framework}
Conversely, Learning from Observation (LfO)---which observes and structures human demonstration videos to teach robots tasks---has achieved high interpretability and reusability by decomposing tasks into sequences of atomic manipulation skills, as systematized in \textbf{LfO 2.0}~\cite{Ikeuchi2026LfO2}. Approximately two years ago, we integrated an LLM into the LfO framework to propose \textbf{Operation Builder}~\cite{Wake2025}, executed on our custom \textbf{TSS framework}~\cite{sasabuchi2023task}, which automatically generated behavior trees from natural language prompts and on-site environment maps. Because LLMs of that generation could not reliably compose long-horizon behavior trees from fine-grained skills, it was necessary to group frequently co-occurring atomic skills into larger macro-skills (\textit{task-cohesions}) derived from human demonstrations. While this facilitated planning of ``what-to-do'' (operation), extracting ``where-to-do'' (operand) parameters from human demonstrations remained a major bottleneck. This study resolves this demonstration-dependency bottleneck by harnessing the commonsense knowledge and spatial reasoning capabilities of modern general-purpose VLMs, allowing direct composition of fine-grained first-principles skills.

\subsection{Code-as-Policies (CaP) and Graph-as-Policies (GaP)}
\textbf{Code-as-Policies (CaP)}~\cite{Liang2023CaP} is a widely known approach that uses LLMs to directly generate robot control programs. While CaP offers flexibility by describing tasks in formats such as Python code, generating code from scratch for every task makes pre-execution verification difficult and results in low reusability across tasks. Moreover, error-handling routines at runtime tend to be ad hoc.

To address these issues, the UC Berkeley group proposed \textbf{Graph-as-Policies (GaP)}~\cite{GaP2026}. GaP represents action policies as typed Directed Acyclic Graphs (DAGs: \texttt{workflow.json}), assigning reusable skill contracts (\texttt{SKILL.md}) to each node. This enables static verification of schemas, types, and graph structure prior to execution, achieving deterministic, safe control with zero VLM calls online alongside complete audit logging. However, GaP's automated graph generation engine (\texttt{gap generate}) relies on a multi-stage, multi-agent architecture with repeated meta-tool calls, incurring high maintenance costs and requiring many API calls and substantial time even for small subgraphs. LFO-BTG distinguishes itself from these prior works by inheriting GaP's typed DAG representation and adopting its open execution engine strictly as a standardized replacement for our discontinued TSS runtime, while replacing the dedicated inference engine with a single general-purpose VLM agent and executing our own first-principles LfO skill library on top of it.

\section{Proposed Framework: LFO-BTG}

\subsection{Overall Architecture: Loosely Coupling Probabilistic Reasoning and Deterministic Execution}
The design philosophy of LFO-BTG is to \textbf{loosely couple probabilistic planning and debugging with deterministic physical execution via a human- and VLM-readable symbolic representation}. The system consists of two layers connected by a symbolic intermediate representation:

\begin{enumerate}[label=\arabic*), leftmargin=*]
    \item \textbf{General-Purpose VLM Agent Layer:} A model-agnostic VLM (Gemini 3.8 + Antigravity in this study) takes natural language instructions and reusable skill specifications to directly generate and edit a typed behavior tree within a single shared context.
    \item \textbf{Symbolic Intermediate Representation:} Unlike the black-box latent space of end-to-end VLAs, this JSON-formatted behavior tree (\texttt{workflow.json}, implemented as a typed DAG) features typed I/O connections and conditional branching (success/failure to safe recovery). Because it is readable by both humans and the VLM, the agent can explicitly inspect and modify both operators (skills) and operands (e.g., coordinates and offsets). An illustrative excerpt of \texttt{workflow.json} is shown in Fig.~\ref{fig:workflow-json}.
    \item \textbf{Deterministic Runtime Layer:} After static pre-verification (schema, type, and graph checks), \texttt{workflow.json} is executed in simulation (e.g., MuJoCo) or on hardware by the open GaP execution engine (\texttt{gap.execute} / \texttt{uv run gap run}), replacing our discontinued TSS runtime. Because zero VLM calls occur online, inference latency is eliminated, and node-level I/O traces and videos ensure reproducibility, safety, and auditability.
\end{enumerate}
\begin{figure}[t]
\begin{lstlisting}[
    basicstyle=\ttfamily\scriptsize,
    breaklines=true,
    frame=single,
    numbers=none,
    captionpos=b,
    xleftmargin=2pt,
    xrightmargin=2pt,
    backgroundcolor=\color{gray!5}
]
{
  "version": 3,
  "meta": {
    "name": "lfo_pick_and_bring_verify",
    "description": "Verify LfO standard skills lfo-pick-pc-nc (PC-NC-a) and lfo-bring-nc-nc (NC-NC) on LIBERO Franka."
  },
  "nodes": {
    "prepare": {
      "type": "script",
      "script": "scripts/prepare.py",
      "inputs": {}
    },
    "pick": {
      "type": "subgraph",
      "ref": "pick_sg",
      "inputs": {
        "ee_pose_at_grasp": { "$ref": "prepare.ee_pose_at_grasp" }
      }
    },
    "bring": {
      "type": "subgraph",
      "ref": "bring_sg",
      "inputs": { ... }
    }
  }
}
\end{lstlisting}
\caption{Excerpt of a generated \texttt{workflow.json} representing a typed behavior tree (DAG). Nodes invoke scripts or skill subgraphs, and data dependencies are explicitly wired via typed references (\texttt{\$ref}).}
\label{fig:workflow-json}
\end{figure}
\subsection{Key Mechanisms: Single-Context Generation and Closed-Loop Self-Debugging}
Rather than relying on GaP's dedicated multi-agent inference engine (\texttt{gap generate}), LFO-BTG operates through two core agentic mechanisms over the typed LfO skill library (detailed in Section~\ref{sec:skills}):
\begin{itemize}[leftmargin=*]
    \item \textbf{Single-Context Graph Generation:} The VLM agent directly synthesizes the entire \texttt{workflow.json} and any auxiliary scripts from existing skill specifications. This lowers planner maintenance costs and allows foundation-model improvements to translate directly into system performance gains.
    \item \textbf{Video-Based Closed-Loop Self-Debugging:} Immediately after generation, the agent runs \texttt{--validate-only} checks or simulator rollouts within seconds and directly inspects the resulting camera videos and execution logs. When collisions, grasp failures, or placement errors occur, it infers the root cause from visual evidence, updates graph operands or extends skill code, and re-executes in a closed loop.
\end{itemize}

\subsection{Evolution from the Conventional Operation Builder and TSS}
LFO-BTG advances our earlier Operation Builder + TSS architecture by removing its primary bottleneck: dependency on human demonstrations. Previously, due to LLM limitations, Operation Builder required macro-skills (\textit{task-cohesions}) to structure ``what-to-do'' (operation), while human demonstrations supplied spatial parameters (``where-to-do'') via LfO. In contrast, LFO-BTG infers both directly over fine-grained, first-principles skills from task instructions and observations, outputting them as nodes (operators) and parameters (operands) of a typed DAG. Combined with video-based self-debugging, the system autonomously converges to a physically consistent plan without prior demonstration data.

\section{Principled LFO Skill Libraries}
\label{sec:skills}
For a VLM to reliably generate and debug behavior trees for long-horizon tasks, the action space must be systematically structured and reusable. In addition to observation routines derived from UC Berkeley's GaP (MORSL)~\cite{GaP2026}, we construct a minimal and sufficient LfO skill library grounded in physical and geometric first principles for grasping and manipulation, respectively. Each skill's inputs, outputs, exit conditions, and allowed tools are strictly typed in \texttt{SKILL.md}.

\subsection{Grasp Skill Library: Closure Theory and Reinforcement Learning}
\begin{figure}
    \centering
    \includegraphics[width=1.0\linewidth, trim=5mm 2.5cm 3cm 4cm, clip]{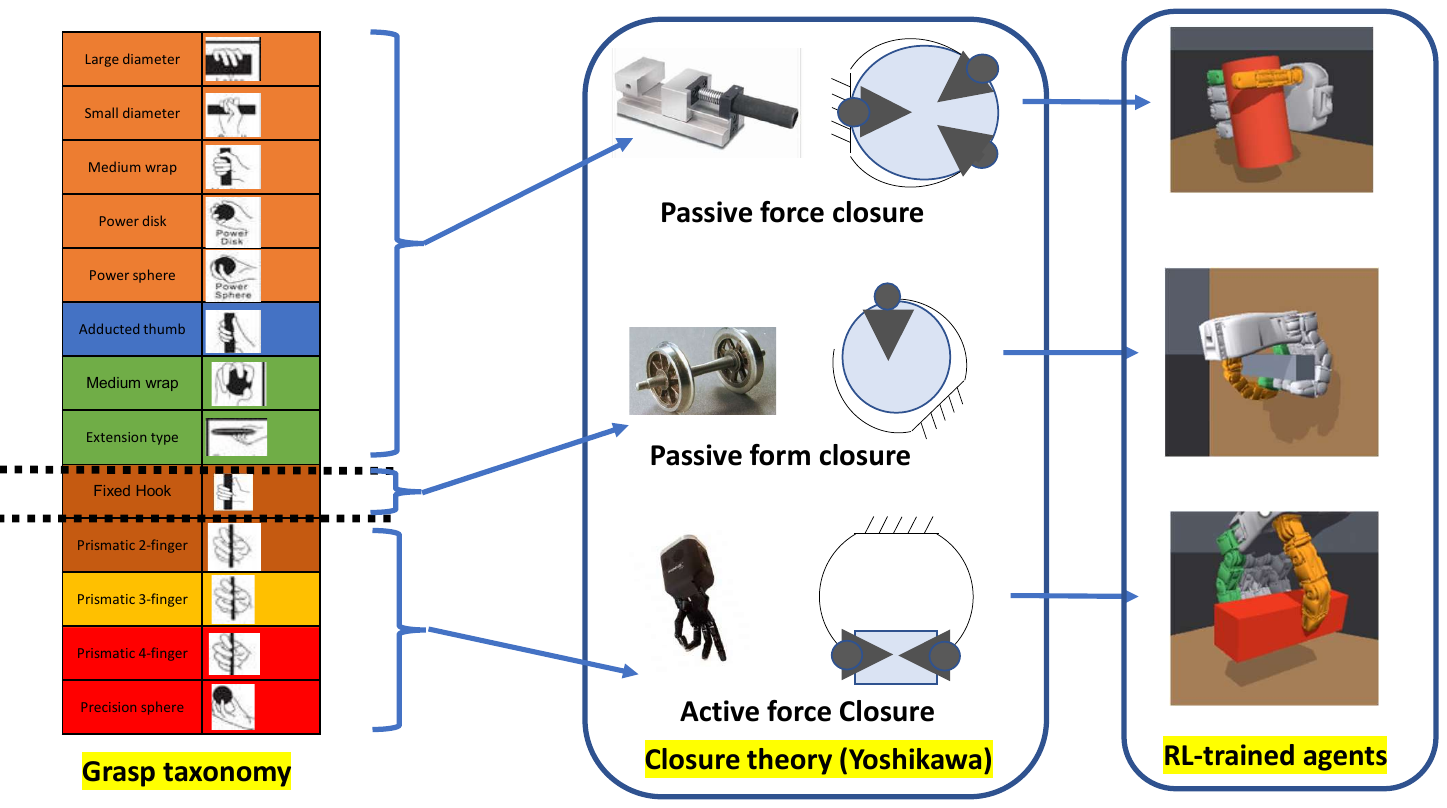}
    \caption{Three grasp skills}
    \label{fig:grasp-skills}
\end{figure}

In conventional robotics, fine-grained classifications based on hand shape and the number of contacting fingers, such as the grasp taxonomy of Feix et al.~\cite{Feix2016Grasp}, have been standard. However, in line with the task-oriented grasping perspective presented by Saito et al.~\cite{SaitoHumanoids},\cite[Ch.~3]{Ikeuchi2026LfO2}, grasp selection depends not only on object geometry but also on the purpose of the task sequence (e.g., pushing, pointing, or writing). Accordingly, we introduce Yoshikawa's closure theory~\cite{Yoshikawa1990Foundations} to consolidate grasping into the following three mechanical categories, as shown in Fig.~\ref{fig:grasp-skills}~\cite[Ch.3~]{Ikeuchi2026LfO2}:

\begin{enumerate}[label=\arabic*), leftmargin=*]
    \item \textbf{Passive-force closure:} Envelops the object with the fingers and palm to maintain high stability against external forces and gravity for cans, bottles, and medium-to-large boxes.
    \item \textbf{Passive-form (Lazy) closure:} Applies a unidirectional hooking force to environmentally constrained objects---such as door levers and handles---without opposing pinching.
    \item \textbf{Active-force closure:} Pinches the object using opposing fingertip forces, enabling post-grasp pose adjustment and precise pick-and-place operations.
\end{enumerate}

Each grasp skill is acquired via multi-size curriculum reinforcement learning using Soft Actor-Critic (SAC), taking the object center position as a hint and the current finger positions and contact force directions as the state. Trained policies—for example, passive force grasping for the HX5 multi-fingered hand—are encapsulated in a \texttt{SKILL.md} file as \texttt{lfo-passive-force-grasp-hx5}, and invoked by the VLM as closed-loop controllers that take object coordinates, half-extents, maximum step count, and torque thresholds as inputs, and return exit conditions (\texttt{grasped} / \texttt{failed}).

\subsection{Manipulation Skill Library: Contact-State Transitions via Kuhn-Tucker Theory}

\begin{figure}[t]
    \centering
    \begin{subfigure}[t]{0.48\linewidth}
        \centering
        \includegraphics[width=\linewidth, trim={1cm 3cm 1cm 1cm}, clip]{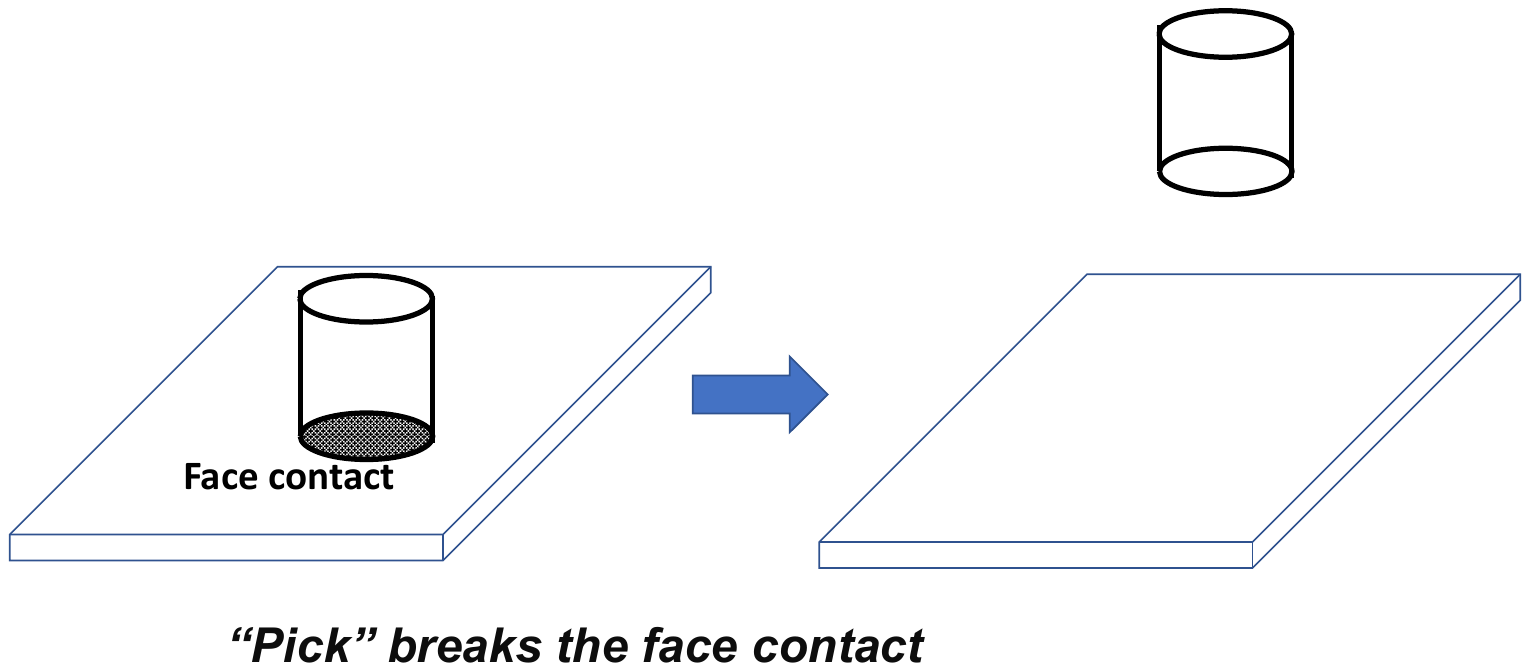}
        \caption{Manipulation skills correspond one-to-one with transitions in face-contact relations. For example, the \texttt{pick} skill can be defined as a transition from an existing unidirectional face-contact state to a contact-free state.}
        \label{fig:left-face-contacts}
    \end{subfigure}
    \hfill
    \begin{subfigure}[t]{0.48\linewidth}
        \centering
        \includegraphics[width=\linewidth,trim={2cm 4cm 2cm 2cm}, clip]{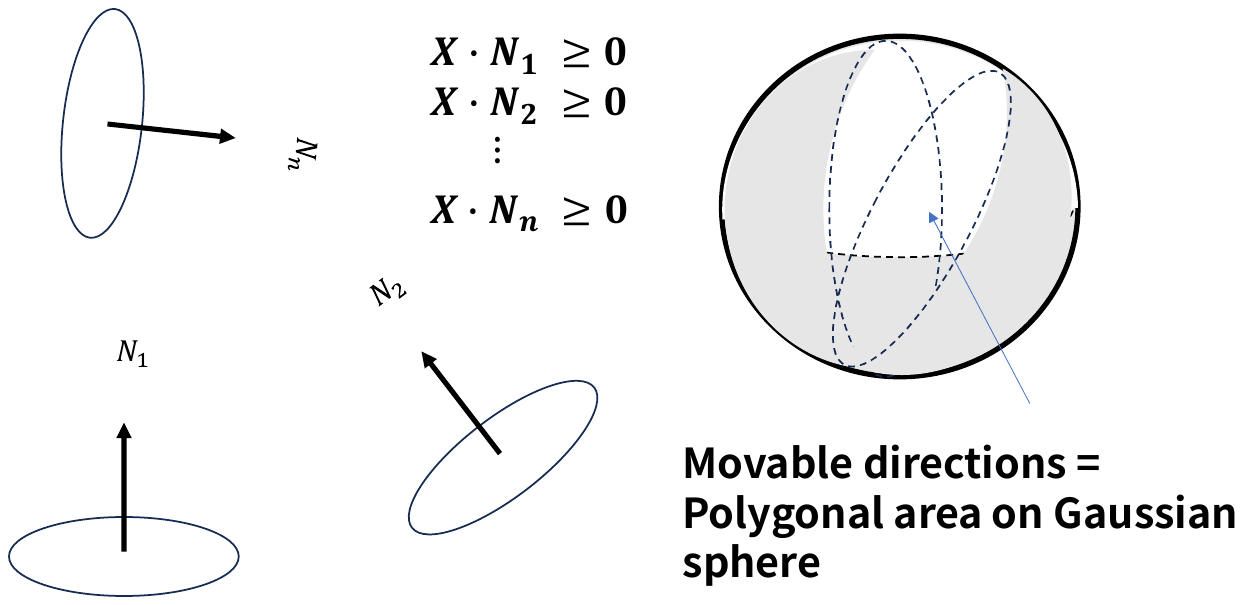}
        \caption{The feasible motion of an object under multi-directional face contact can be defined as the solution space of a system of linear inequalities.}
        \label{fig:right-face-contacts}
    \end{subfigure}
    \caption{Manipulation skills and contact-constraint inequalities.}
    \label{fig:face-contacts}
\end{figure}

The design of manipulation skills is grounded in the principle that ``primitive manipulation actions induce contact-state transitions between objects'' (see Fig.~\ref{fig:left-face-contacts})~\cite{Ikeuchi1994}, and the semantic manipulation framework developed from it by Ikeuchi et al.~\cite{Ikeuchi2024IJRR}. Furthermore, the systematic design methodology for this contact-state-transition-based skill library is detailed in Takamatsu et al.~\cite{Takamatsu2026IJRR}.

Under multi-directional face contact, the feasible motion directions $X$ of an object are represented as a polygonal region on the Gaussian sphere, as shown in Fig.~\ref{fig:right-face-contacts}, given by the solution to a system of linear inequalities:
\begin{equation}
\begin{cases}
X \cdot N_1 \ge 0, \\
X \cdot N_2 \ge 0, \\
\quad \vdots \\
X \cdot N_n \ge 0,
\end{cases}
\end{equation}
where $N_i$ denotes the contact normal vectors. According to Kuhn-Tucker theory, these solution regions can be classified into a limited set of classes (seven classes) ranging from NC (free space) through PC, TR, OT, PR, and OP, to FT (fully constrained). Transitions between these seven classes correspond to primitive actions. Theoretically, $7 \times 7 = 49$ transitions could exist; however, it can be proven that only 20 physically possible transitions (20 primitive actions) actually exist. Moreover, an analysis of occurrence frequencies in YouTube videos revealed that the majority of everyday tasks concentrate on a small number of canonical transitions (pick, place, bring, wipe, drawer open/close, and door open/close). See \cite[Ch.4]{Ikeuchi2026LfO2} for more detailed discussions.

Based on this insight, LFO-BTG implements and integrates 12 verified skills---including
\begin{itemize}[leftmargin=*]
    \item \texttt{lfo-pick-pc-nc}
    \item \texttt{lfo-bring-nc-nc}
    \item \texttt{lfo-place-nc-pc}
    \item \texttt{lfo-draweropen-op-pr}
    \item \texttt{lfo-draweradjust-pr-pr}
    \item \texttt{lfo-drawerclose-pr-op}
    \item \texttt{lfo-rotateopen-or-rv}
    \item \texttt{lfo-rotateadjust-rv-rv}
    \item \texttt{lfo-rotateclose-rv-or}
    \item \texttt{lfo-insert-nc-pr}
    \item \texttt{lfo-extract-pr-nc}
    \item \texttt{lfo-wipe-pc1-pc1}
\end{itemize} ---with typed inputs and outputs (e.g., $\mathrm{SE}(3)$ poses, insertion depth, mean normal force) and explicit exit states (e.g., \texttt{Detached/Failed}, \texttt{Seated/Jammed/Failed}). In addition, the library includes macro-skills such as mobile base locomotion, door-handle detection and actuation, and bimanual handover.

\subsection{Observation Skill Library}
For visual perception, we directly reuse the 10 observation skills provided by GaP (MORSL)~\cite{GaP2026} without modification. These skills take RGB-D observations and provide standardized spatial representations---such as 3D oriented bounding boxes (OBBs), part and functional feature estimates, deformable linear object centerlines, and collision obstacle maps---that serve as the inputs to our grasp and manipulation skills. For full implementation details, we refer the reader to~\cite{GaP2026}.

\section{Case Studies and Evaluation}

To evaluate the effectiveness, physical constraint reasoning capability, self-debugging mechanism, and limitations of LFO-BTG, we conducted four case studies and a quantitative efficiency comparison.

\subsection{Case Study 1: Automated Simulation Environment Construction from Natural Language}
\begin{figure}[h]
    \centering
    \includegraphics[width=\linewidth,trim={0 3.7cm 0 4cm},clip]{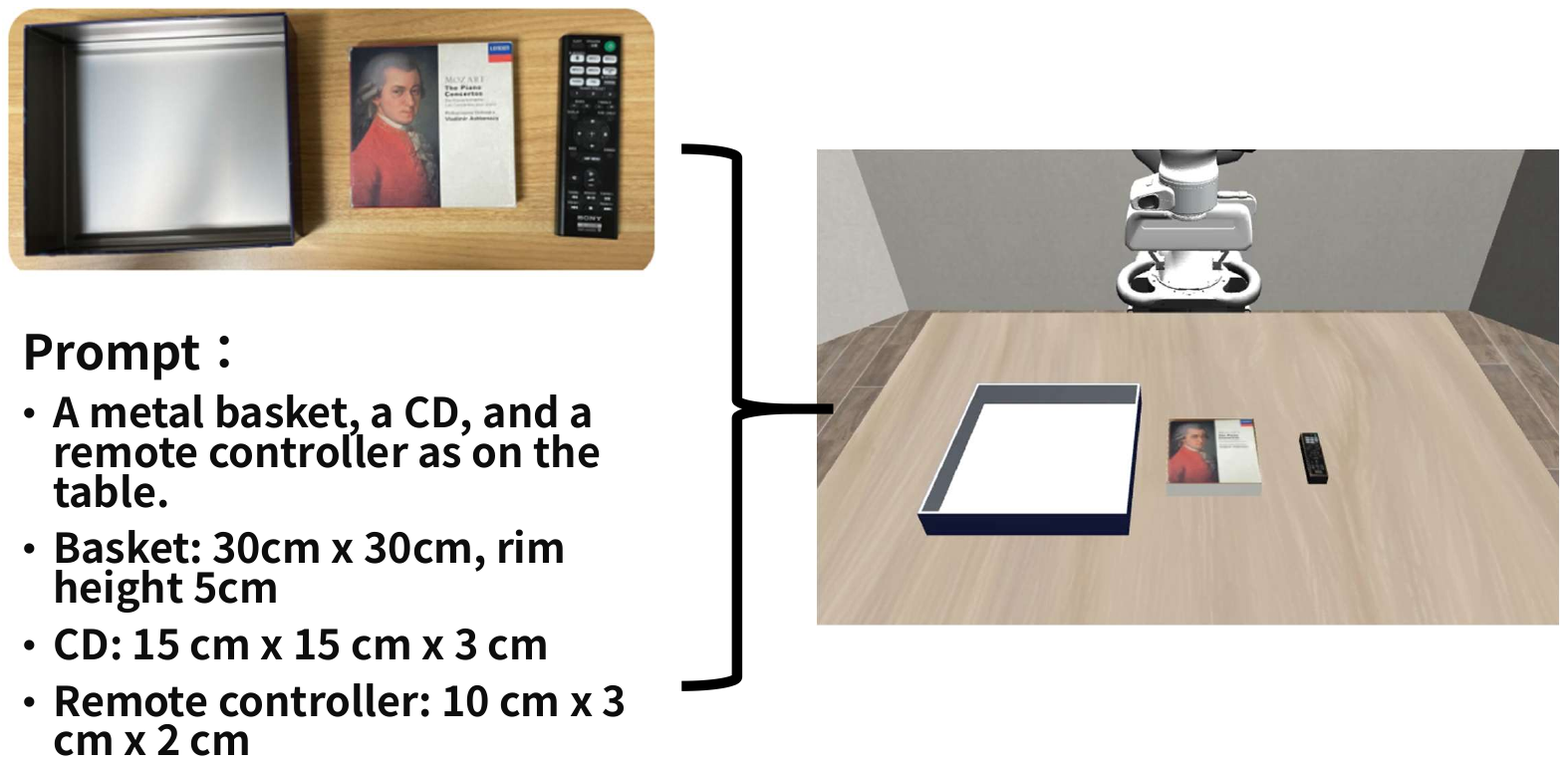}
    \caption{Input prompt and automatically generated simulation environment.}
    \label{fig:sim-env}
\end{figure}

When given only a natural language prompt describing a tabletop configuration---a metal basket ($30\,\text{cm} \times 30\,\text{cm}$ with a $5\,\text{cm}$ rim), a CD ($15\,\text{cm} \times 15\,\text{cm} \times 3\,\text{cm}$), and a remote controller ($10\,\text{cm} \times 3\,\text{cm} \times 2\,\text{cm}$)---the general-purpose VLM agent (LFO-BTG) automatically constructed the corresponding MuJoCo simulation environment as shown in Fig.~\ref{fig:sim-env}. This confirms that the agent can streamline not only task planning but also the setup of verification environments.

\subsection{Case Study 2: Prior Reasoning on Physical Constraints (GaP vs.\ LFO-BTG)}
We compared conventional GaP~\cite{GaP2026} and LFO-BTG on the task ``pick up the CD and place it in the basket.'' Although GaP automatically assembled four subgraphs (object perception $\rightarrow$ container perception $\rightarrow$ grasping $\rightarrow$ transport) along with recovery procedures, it lacked prior reasoning over physical constraints. Consequently, it uniformly selected \texttt{top\_down\_grasp\_candidates} and failed to resolve the geometric contradiction that a flat CD ($15\,\text{cm}$ wide) exceeds the maximum opening width of the Panda gripper ($8\,\text{cm}$) and therefore cannot be pinched from directly above. 

\begin{figure}[h]
    \centering
    \includegraphics[width=\linewidth,trim={0 7cm 0 10cm}, clip]{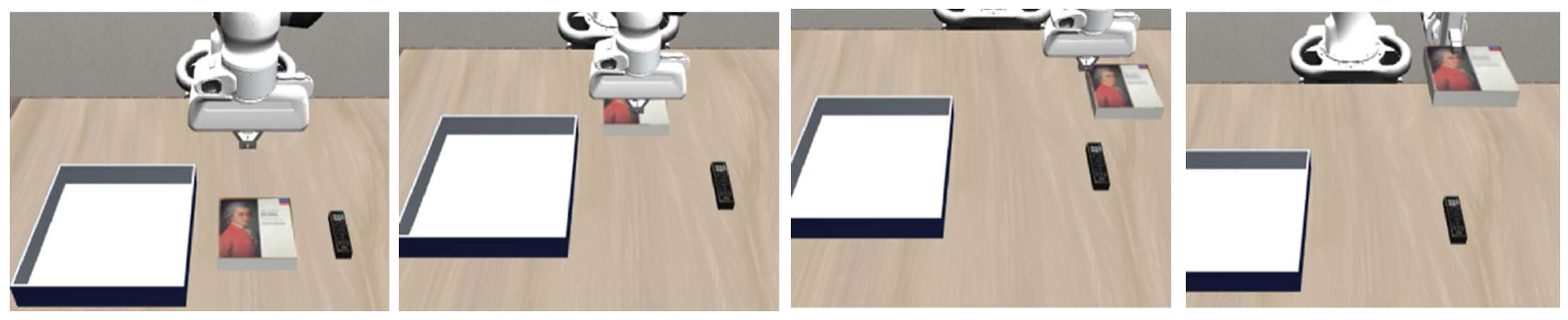}
    \caption{LFO-BTG's plan for grasping the CD. By analyzing the gripper width relative to the CD's dimensions, the system discovered that the CD could be grasped from the side. To execute this, it pushed the CD along a collision-free path to the edge of the table, grasped the overhanging edge from the side, and placed it into the basket.}
    \label{fig:grasping-CD}
\end{figure}

In contrast, LFO-BTG autonomously generated a physically executable behavior tree that accounted for the relationship between object dimensions and gripper workspace: it planned to push the CD along a collision-free path toward the edge of the table until it slightly overhung, grasp the exposed edge from the side, and transport it into the basket. See Fig.~\ref{fig:grasping-CD}

\subsection{Case Study 3: Video-Based Closed-Loop Self-Debugging and Emergence of Hybrid Refinement}
\begin{figure}[h]
    \centering
    \includegraphics[width=\linewidth, trim={3.5cm 3cm 3cm 3cm}, clip]{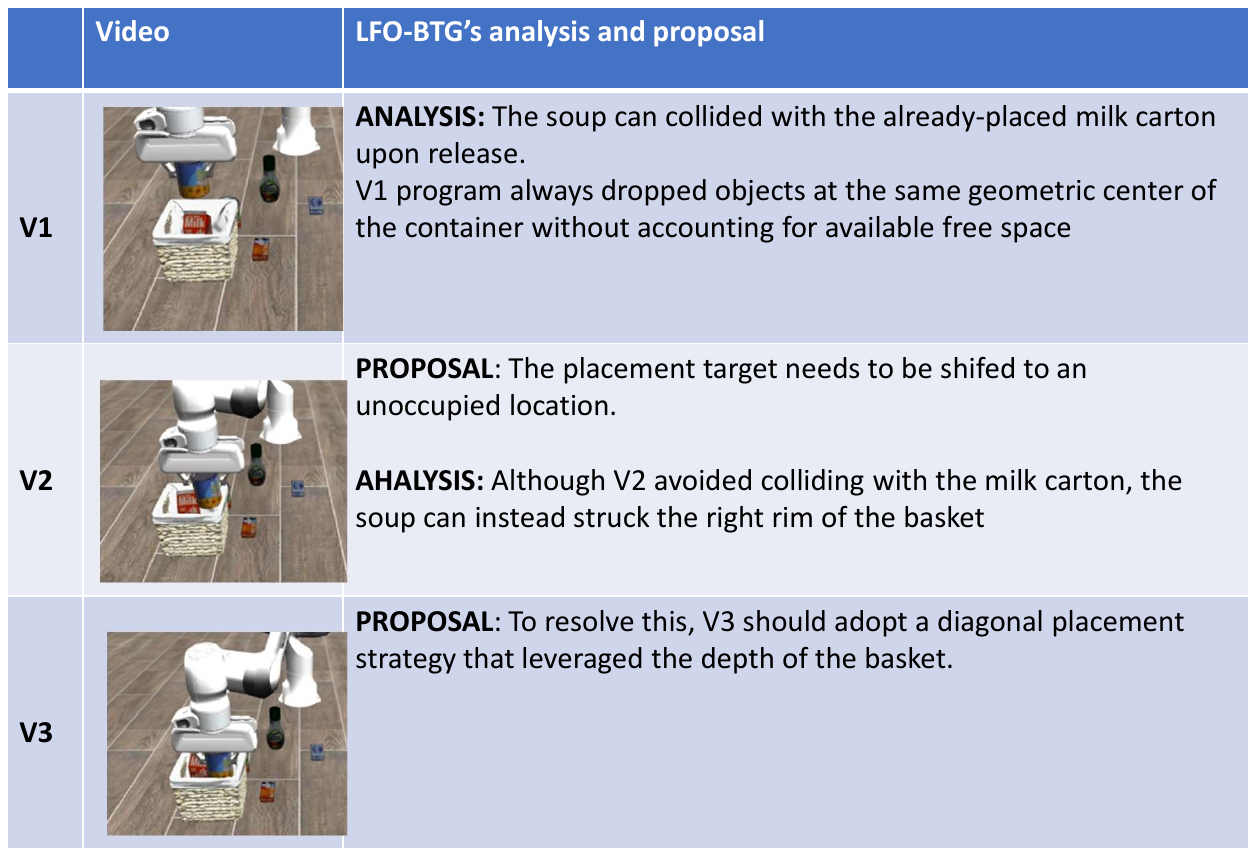}
    \caption{LFO-BTG analyzes the failure of placing the milk carton and soup can into the basket, identifies the root cause, and generates a revised plan to avoid it.}
    \label{fig:self}
\end{figure}

We evaluated closed-loop self-debugging using simulation execution videos (V1--V3) on the long-horizon task ``pick up the milk carton and place it in the basket, then pick up the soup can and place it in the basket.'' See Fig.~\ref{fig:self}.

\begin{itemize}[leftmargin=*]
    \item \textbf{V1 (Initial Failure and Root-Cause Diagnosis):} Upon inspecting execution video V1, the LFO-BTG visually identified that ``the soup can collided with the corner of the previously placed milk carton, bounced off, and fell outside the basket,'' diagnosing the root cause as ``always dropping objects at the geometric center of the container.''
    \item \textbf{V2 (First Revision and Re-Analysis):} The LFO-BTG added \texttt{offset\_y: +0.04} ($4\,\text{cm}$ to the right) to the drop-pose computation node. Analyzing the re-executed video V2, it accurately pointed out at the frame level (Frames 410--420) that although the collision with the milk carton was avoided, the soup can contacted the thick right rim of the basket and slid off to the outside.
    \item \textbf{V3 (Diagonal Placement via Spatial Reasoning):} The LFO-BTG geometrically reasoned that ``along the left-right ($Y$) axis alone, the combined width of the two objects ($10.6\,\text{cm}$) leaves almost no margin inside the $11\,\text{cm}$ inner width,'' and proposed and implemented a \textbf{diagonal placement} utilizing the depth ($X$ axis, $\approx 15\,\text{cm}$): milk at $(-2.5\,\text{cm}, -2.5\,\text{cm})$ and soup can at $(+1.0\,\text{cm}, +2.5\,\text{cm})$, successfully completing the task.
\end{itemize}

Notably, during this refinement process, the LFO-BTG autonomously exhibited a two-stage hybrid solution. First, it performed a \textbf{CaP-like (Code-as-Policies) refinement} by directly editing an existing Python skill (\texttt{compute\_drop\_pose.py}) to add \texttt{offset\_x} and \texttt{offset\_y} arguments. Second, it combined this with a \textbf{GaP-like refinement} by assigning distinct offset values to the two transport nodes within \texttt{workflow.json}.

\subsection{Case Study 4: Human-in-the-Loop in Deformable-Object Manipulation}

\begin{figure}[h]
    \centering
    \includegraphics[width=\linewidth, trim={1cm 5cm 1cm 4.5cm}, clip]{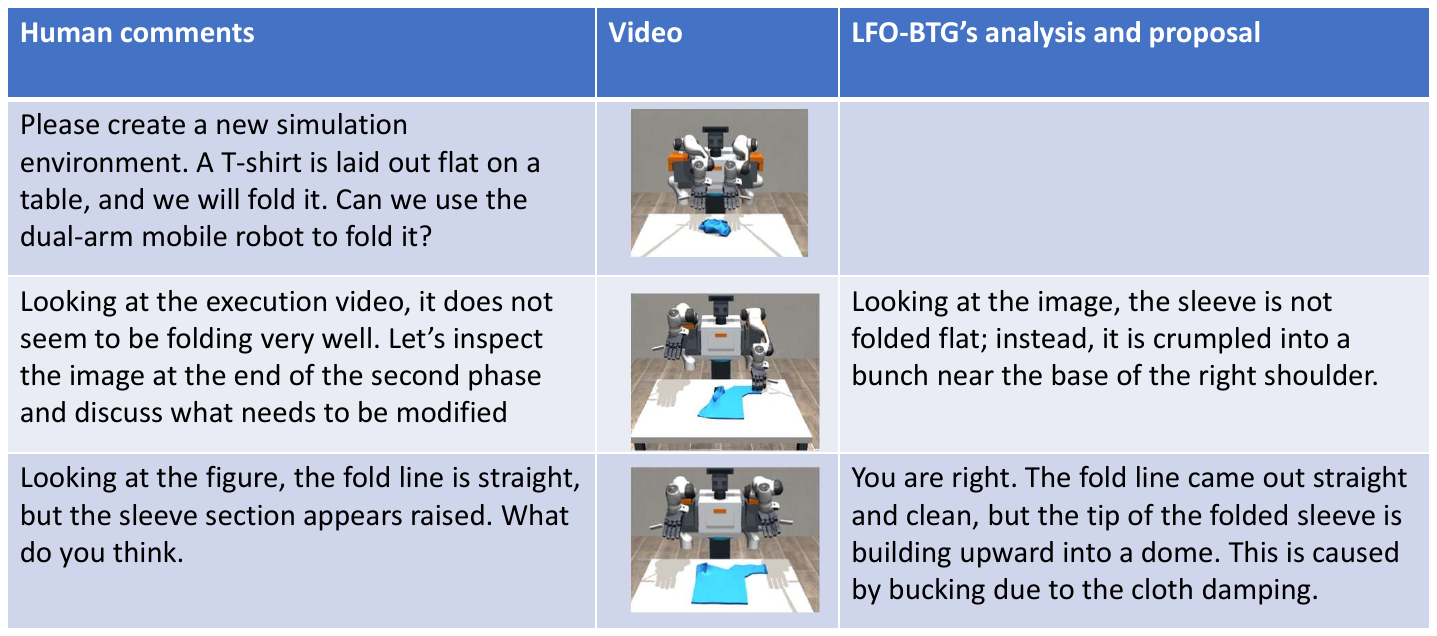}
    \caption{An illustrative excerpt of the human--LFO-BTG dialogue.}
    \label{fig:human}
\end{figure}

In a T-shirt folding task with a dual-arm mobile robot, we built an environment that detects keypoints solely from the head-mounted RGB-D camera without oracle information, and evaluated iterative improvements (V1--V3). Guided by human feedback, diagnosing the ``bunched-up sleeve ($5\,\text{cm}$-high wrinkle)'' from the front view after V1, adjusting buckling and release heights, and tuning simulator cloth parameters (out-of-plane damping and edge constraints) substantially improved task execution. This case study indicates that while autonomous VLM debugging is highly effective for rigid-body tasks, \textbf{human-in-the-loop} intervention remains more efficient for identifying physical parameters of deformable objects and resolving ambiguity in task intent. Fig.~\ref{fig:human} shows an excerpt of the interaction between the human operator and LFO-BTG for reference.

\subsection{Quantitative Efficiency Comparison (GaP vs.\ LFO-BTG)}
In terms of generation efficiency, conventional \texttt{gap generate} required \textbf{27 API calls} to produce just three subgraphs (\texttt{generated\_place\_wipe}) due to its multi-stage, multi-agent architecture and repeated meta-tool invocations. By contrast, LFO-BTG generates the entire \texttt{workflow.json} and associated scripts within a single shared context and performs automated verification via \texttt{--validate-only} and MuJoCo in seconds, completing the process in \textbf{2--3 turns (1--2 minutes)}.

\section{Discussion and Conclusion}

\subsection{Advantages of Loose Coupling via a Symbolic Intermediate Representation}

\begin{figure}
    \centering
    \includegraphics[width=\linewidth,trim={1cm 1cm 1cm 1cm}, clip]{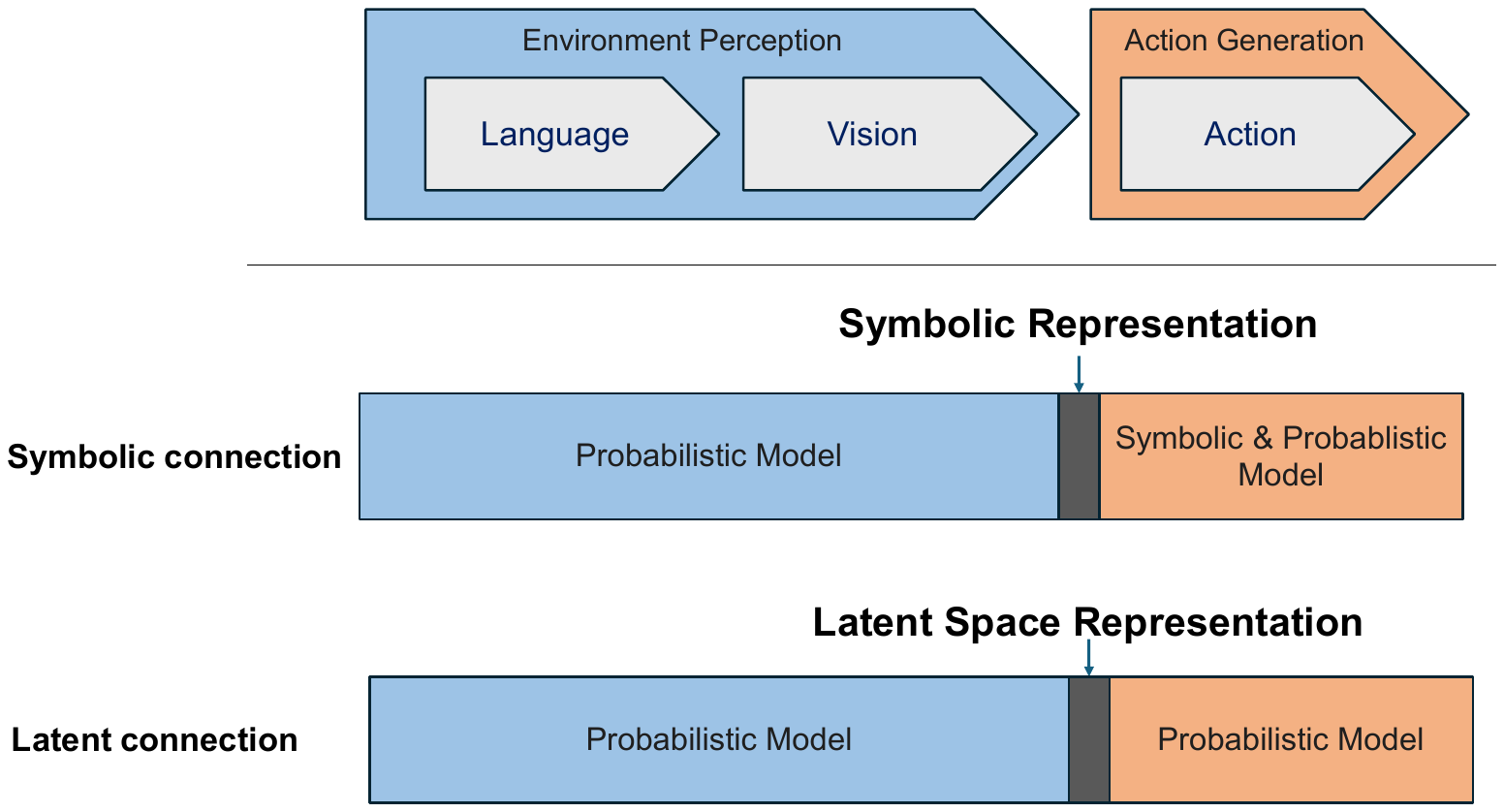}
    \caption{Symbolic connection vs latent connection}
    \label{fig:E2E}
\end{figure}

The most significant finding of this study is that \textbf{loosely coupling a probabilistic general-purpose VLM (planning and debugging) with a skill execution platform via a readable symbolic intermediate representation (\texttt{workflow.json}; the symbolic connection approach) is highly effective}.
See Fig.~\ref{fig:E2E}. When perception and action generation are coupled inside a black-box latent space as in end-to-end VLA models, issues such as data scarcity, runtime non-determinism, and difficulty in tracing failure causes are difficult to avoid.

In contrast, the general-purpose VLM (Gemini 3.8) achieved advanced physical reasoning and self-debugging in LFO-BTG for three reasons:
\begin{enumerate}[label=\arabic*), leftmargin=*]
    \item The structure of a behavior tree (\texttt{workflow.json}), which is a symbolic representation, is directly readable and editable by the VLM as well as human.
    \item The VLM can semantically understand skill parameters (operands) and spatial knowledge (positions, offsets, and dimensional constraints).
    \item The role of each skill (operator) is clearly defined based on first principles (closure theory and Kuhn-Tucker theory). However, its implementation may be either procedural or probabilistic.
\end{enumerate}

Thus, rather than investing effort in building custom planners or multi-stage, multi-agent inference harnesses, focusing on \textbf{curating reusable skill assets and a runtime platform} while delegating the planning and debugging layer to rapidly evolving general-purpose agents represents a practical architecture that keeps maintenance costs low while benefiting from long-term advances in foundation models. Note that, as long as the skill specifications themselves are deterministically and clearly defined, the implementations of these reusable skills need not be purely procedural; they can also be based on reinforcement learning or lightweight VLA models.

\subsection{Comparison of CaP, GaP, and LFO-BTG}
The prior approach \textbf{Code-as-Policies (CaP)}~\cite{Liang2023CaP} offers the flexibility of having an LLM write a new single Python script for each task, yet it lacks static pre-verification, often causing defects to surface only at runtime. Because it relies on simple geometric APIs, error recovery tends to be ad hoc, and both auditability beyond console logs and cross-task reusability remain low.

In contrast, \textbf{Graph-as-Policies (GaP)}~\cite{GaP2026} represents action policies as typed DAGs (\texttt{workflow.json}) and composes reusable skills based on typed contracts (\texttt{SKILL.md}). This achieves pre-execution batch checking of schemas, types, and graph structures; explicit error recovery via conditional branching; structured node-level I/O logging; and high reusability without rewriting code.

\textbf{LFO-BTG} inherits these architectural advantages from GaP---static pre-verification, safe automatic interruption and recovery (gripper opening and retraction), complete execution traces (automatic saving of camera images and videos), and high reusability---by adopting GaP's open execution engine as a standardized replacement for our discontinued TSS runtime platform. On top of that, it differs clearly from GaP in two respects. First, regarding \textbf{the agent responsible for workflow creation}, whereas GaP relies on a dedicated automated planner to generate DAGs, LFO-BTG employs a model-agnostic, general-purpose coding agent that directly creates DAGs and performs iterative debugging using simulation videos based on \texttt{SKILL.md}. Second, regarding \textbf{the design principle of low-level skills}, LFO-BTG integrates 12 verified LfO skills (SAC grasping, visual servoing, force-controlled insertion, etc.) built upon Yoshikawa's closure theory and contact-state transitions from Kuhn-Tucker theory, providing a structured action space that agents can manipulate reliably.

\subsection{Limitations and Future Work}
As demonstrated in Case Study~4 (T-shirt folding), while video-based autonomous VLM debugging exhibits strong convergence in rigid-body manipulation tasks, \textbf{human-in-the-loop} intervention remains more efficient for identifying physical parameters of deformable objects (such as out-of-plane damping and edge constraints) and resolving ambiguities in task intent. Future work will refine the interface for seamlessly switching between autonomous debugging and interactive human intervention, integrate lightweight VLA skills running on local edge hardware for physical robots, and expand deployment to a broader range of real-world tasks.

\subsection{Conclusion}

This paper proposed \textbf{LFO-BTG}, a framework that evolves our earlier Operation Builder + TSS paradigm based on the symbolic connection approach by overcoming its dependency on human demonstrations while eliminating the maintenance and efficiency challenges of GaP's dedicated inference engine. 
By integrating a first-principles LfO skill library grounded in Yoshikawa's closure theory and Kuhn-Tucker theory, a runtime platform adopted from GaP for typed behavior trees (\texttt{workflow.json}), and video-based closed-loop self-debugging via a general-purpose VLM, we demonstrated that physically consistent long-horizon task plans can be constructed rapidly and safely without prior human demonstrations. The symbolic connection approach offers a practical design methodology that reconciles the rapid evolution of probabilistic foundation models with the reproducibility and safety demands of robotics.

\bibliographystyle{IEEEtran}
\bibliography{sample}

\end{document}